%% file: main.tex
\pdfoutput=1
\documentclass[conference]{IEEEtran}
\IEEEoverridecommandlockouts

\usepackage{cite}
\usepackage{microtype}
\usepackage{amsmath,amssymb,amsfonts}
\usepackage{graphicx}
\usepackage{textcomp}
\usepackage{xcolor}
\usepackage{booktabs}
\usepackage{multirow}
\usepackage{url}
\usepackage{hyperref}

\hypersetup{
  colorlinks=true,
  linkcolor=black,
  citecolor=black,
  urlcolor=blue
}

\begin{document}

\title{Resilient 3D Object Detection under Beam Sparsity: Structured Scan-Line Supervision and Soft Cross-Modal Gating}

\author{
\IEEEauthorblockN{Di Sun}
\IEEEauthorblockA{School of Marine Sciences, Sun Yat-sen University\\
Email: sund9@mail2.sysu.edu.cn}
}

\maketitle

\begin{abstract}
LiDAR 3D detectors trained on dense 64-beam scans degrade sharply under reduced vertical beam resolution, range attenuation, and sparse sensors. Uniform random point dropout offers incomplete mitigation because it fails to reproduce periodic vertical scan-line gaps. Across all 3,769 KITTI validation frames under HDL-64E-subsampled 32-/16-beam scans and synthetic range decay, we evaluate 18 frozen 3-seed models spanning 2D-pillar PointPillars and 3D sparse-voxel SECONDNet under two zero-architecture-change components: (1) mixed structured scan-line and uniform training keeping all ground-truth boxes (\texttt{A2\_nofilter}), and (2) zero-retraining Camera--LiDAR soft gating (\texttt{SoftFusion\_2D}) via near-plane-clipped projection and greedy COCO-to-KITTI association. On 16-beam scans, \texttt{A2\_nofilter} beats uniform dropout by $+4.84$/$+7.71$/$+3.40$\,pp Moderate $\text{AP}_{R40}$ on PointPillars (Car/Ped/Cyc) and $+9.00$/$+18.66$/$+9.27$\,pp on SECONDNet. \texttt{SoftFusion\_2D} preserves 100\% of the maximum recall ceiling (avoiding a $-33.0$ to $-34.6$\,pp HardVeto Cyclist recall collapse), cuts Clean-64 Pedestrian FP@R by $46.1\%$ (PointPillars) and $28.8\%$ (SECONDNet) relative to structured-training Raw, halves Car ECE, and lifts 16-beam SECONDNet to $67.58$/$48.47$/$46.69$\,pp. Sequential RTX~3060 inference reaches 15.0--19.7\,FPS with $1.44$\,ms CPU fusion overhead. We candidly report an architecture-dependent clean trade-off: PointPillars Clean-64 Cyclist AP drops $-2.17$\,pp under \texttt{A2\_nofilter} (failing our $-0.5$\,pp gate) and $-2.83$\,pp with soft fusion vs.\ Plain Raw, whereas SECONDNet improves from $66.15$ to $67.77$\,pp and $68.45$\,pp.
\end{abstract}


\section{Introduction}
Reliable 3D perception in autonomous driving and mobile robotics must tolerate severe sensor-density shifts: deployment vehicles frequently transition between 64-beam reference sensors and 32- or 16-beam solid-state/mechanical units, encounter range-dependent return loss in adverse weather or low-reflectivity surfaces, and suffer beam masking from occlusion or hardware degradation~\cite{geiger2012kitti,geiger2013ijrr,triess2020scan}. Yet standard 3D detectors such as PointPillars~\cite{lang2019pointpillars} and SECONDNet~\cite{yan2018second} exhibit catastrophic recall collapse and geometric false-positive (FP) inflation when evaluated out-of-distribution (OOD) on sparse beams.

A widely adopted mitigation is uniform random point dropout during training. However, uniform thinning preserves high-frequency vertical ring sampling everywhere and merely lowers local point density isotropically. As our cross-architecture experiments reveal, periodic scan-line absence (e.g., retaining 1 in 4 elevation beams) degrades 3D sparse-voxel backbones far more severely than uniform thinning---a gap we hypothesize stems from disrupted vertical neighborhood connectivity---especially in SECONDNet, where uniform dropout gains only $+1.01$\,pp across three seeds on HDL-64E-subsampled 16-beam Cars ($57.29 \to 58.31$\,pp) whereas structured scan-line training reaches $67.30\pm0.05$\,pp.

Deploying structured scan-line augmentation in practice exposes two subtle failure modes that have received limited controlled analysis:
\begin{enumerate}
  \item \textbf{Low-support supervision trade-off:} In the seed-666 PointPillars ablation (3,769 Clean-64 frames), the filtered and ignored variants obtain Clean-64 Cyclist AP of $60.97$, $60.61$, and $61.29$\,pp, respectively, compared with $63.86$\,pp for Plain (differences of $-2.89$, $-3.25$, and $-2.57$\,pp). Removing the $<5$-point GT filter from the mixed-augmentation arm raises AP from $60.61$ to $63.04$\,pp, but does not fully recover Plain performance. Across three PointPillars seeds, \texttt{A2\_nofilter} remains $-2.17$\,pp below Plain on Clean-64 Cyclists and fails the pre-specified clean-domain gate. These comparisons show a benefit from retaining GT within this controlled ablation; they do not establish that GT filtering alone explains the remaining loss.
  \item \textbf{Hard camera veto vs.\ soft cross-modal calibration:} Sparse LiDAR geometry alone struggles to reject pole/foliage false positives and loses confidence cues. Yet score-only out-of-fold Temperature Scaling~\cite{guo2017calibration} leaves OOD ranking unchanged, while hard 2D camera vetoing (discarding 3D boxes with zero 2D overlap) catastrophically truncates Clean-64 Cyclist maximum recall by $-33.0$ to $-34.6$\,pp when off-the-shelf COCO detectors fail to pair a rider and bicycle. Soft multiplicative gating with a positive floor ($0.25 + 0.75 e$) suppresses geometric FPs without ever cutting recall.
\end{enumerate}

Our contributions are fourfold:
\begin{itemize}
  \item \textbf{Controlled Cross-Architecture Sparsity Mechanism Study:} Under identical weight initializations, update budgets, and a deterministic 3,769-frame HDL-64E scan-unfolding benchmark, we quantify on HDL-64E-subsampled 32/16-beam scans that 3D sparse-voxel SECONDNet gains $1.9\times$--$2.7\times$ more than 2D-pillar PointPillars from structured scan-line training over uniform dropout, and formulate a vertical voxel-connectivity hypothesis for this asymmetry.
  \item \textbf{Controlled Supervision Policy Ablation:} We compare GT filtering, target-ignore masking, and unchanged GT supervision under matched seed-666 mixed-augmentation runs. Retaining all GT improves Clean-64 Cyclist AP by $+2.43$\,pp over the filtered variant, while the three-seed PointPillars result still shows a $-2.17$\,pp gap from Plain. We report this negative result alongside the $+1.62$\,pp clean Cyclist gain observed on SECONDNet.
  \item \textbf{Zero-Retraining Soft Cross-Modal Gating \& Honest Boundary Audit:} Using unmodified pretrained COCO 2D detectors and near-plane-clipped homogeneous projection, \texttt{SoftFusion\_2D} outperforms drive-disjoint Temperature Scaling and Hard Veto across 3,769 frames, cutting Clean-64 Pedestrian FP@R by up to $46.1\%$ relative to structured-training Raw and halving Car ECE while preserving 100\% recall ceilings---alongside candid documentation of the clean PointPillars Cyclist boundary under COCO taxonomy mismatch.
  \item \textbf{Real-Time Deployment Pareto on Edge-Class GPU:} Benchmarking four torchvision 2D variants on an RTX~3060 12\,GB GPU shows that FP32 Faster R-CNN MobileNetV3-Large FPN (800\,px) achieves the Pareto frontier over lower-resolution and SSDLite alternatives, delivering 15.0--19.7\,FPS sequentially (up to 21.5\,FPS at 320\,px) with $1.44$\,ms CPU fusion overhead.
\end{itemize}

\section{Related Work}
\subsection{LiDAR 3D Object Detection Architectures}
Modern LiDAR detectors discretize irregular point clouds either into vertical columns collapsed onto a 2D bird's-eye-view pseudo-image (PointPillars~\cite{lang2019pointpillars}) or into 3D voxel grids processed by 3D sparse submanifold convolutions~\cite{zhou2018voxelnet,yan2018second,yin2021centerpoint} inside toolboxes such as OpenPCDet~\cite{openpcdet2020}. Because 2D BEV pillars integrate vertically across $z$, missing scan lines reduce feature magnitude without altering spatial support in the $(x,y)$ plane. By contrast, 3D sparse convolutions operate on discrete $0.1$\,m vertical steps and depend directly on adjacent elevation occupancy, suggesting a structural hypothesis for architectural asymmetry under periodic beam loss.

\subsection{Scan Unfolding and Sparsity Robustness}
Recovering elevation ring indices from KITTI Velodyne scans via yaw wraparound has been used for range-image semantic segmentation~\cite{triess2020scan}. Prior beam-gap remedies include cross-beam teacher--student distillation (LiDAR Distillation~\cite{wei2022lidardistillation}) and density-insensitive domain adaptation (DTS~\cite{hu2023dts}), while Robo3D~\cite{kong2023robo3d} systematically benchmarks 3D perception under sensor corruptions including beam loss. Rather than modifying detector inputs, adding distillation teachers, or adapting to target-domain unlabeled data, we precompute read-only per-point ring IDs---including for GT database crop donors---solely to drive mixed structured/uniform training subsampling for stock 4D $(x,y,z,i)$ models.

\subsection{Decision-Level Camera--LiDAR Fusion and Calibration}
Early projection methods such as Frustum PointNets~\cite{qi2018frustum}, PointPainting~\cite{vora2020pointpainting}, and unified BEV feature fusion such as BEVFusion~\cite{liu2023bevfusion} tightly couple camera encoders into 3D backbones, requiring joint multimodal retraining and degrading sharply under camera outages. Late candidate fusion such as CLOCs~\cite{pang2020clocs} combines 2D and 3D predictions before NMS via learned neural heads. Our \texttt{SoftFusion\_2D} adopts a zero-retraining, fixed multiplicative gating factor calibrated directly against post-hoc Temperature Scaling~\cite{guo2017calibration} and hard 2D vetoing under strict recall-preserving metrics.

\section{Methodology}
\subsection{Deterministic Scan Unfolding and Physical Sparsity Protocol}
KITTI raw Velodyne files~\cite{geiger2013ijrr} omit factory laser ring IDs and store points in azimuth scan order. Following Triess et al.~\cite{triess2020scan}, for each frame we compute $\theta_k = \text{atan2}(y_k, x_k) \bmod 2\pi$ in double precision and split scan rows whenever $\theta_{k+1} - \theta_k < -\pi$. Across all 3,769 KITTI validation frames, this yields 3,761 complete 64-row scans and 8 physically incomplete scans (39--62 observed rows), with median elevation pitch strictly decreasing from top to bottom up to minor sensor jitter ($\max \Delta \text{median} = 0.392^\circ \le 1.0^\circ$). We retain original row prefixes without fabricating beams: \texttt{lidar32} selects even rows ($\text{row} \bmod 2 = 0$), and \texttt{lidar16} selects every fourth row ($\text{row} \bmod 4 = 0$). To test non-beam range attenuation, \texttt{range\_decay} applies deterministic per-point Bernoulli retention with $p=0.9$ ($r < 20$\,m), $0.5$ ($20 \le r < 40$\,m), and $0.25$ ($r \ge 40$\,m) over 3D slant range $r = \sqrt{x^2+y^2+z^2}$ prior to standard field-of-view (FOV) and voxelization bounds.

\begin{figure*}[t]
  \centering
  \includegraphics[width=0.72\textwidth]{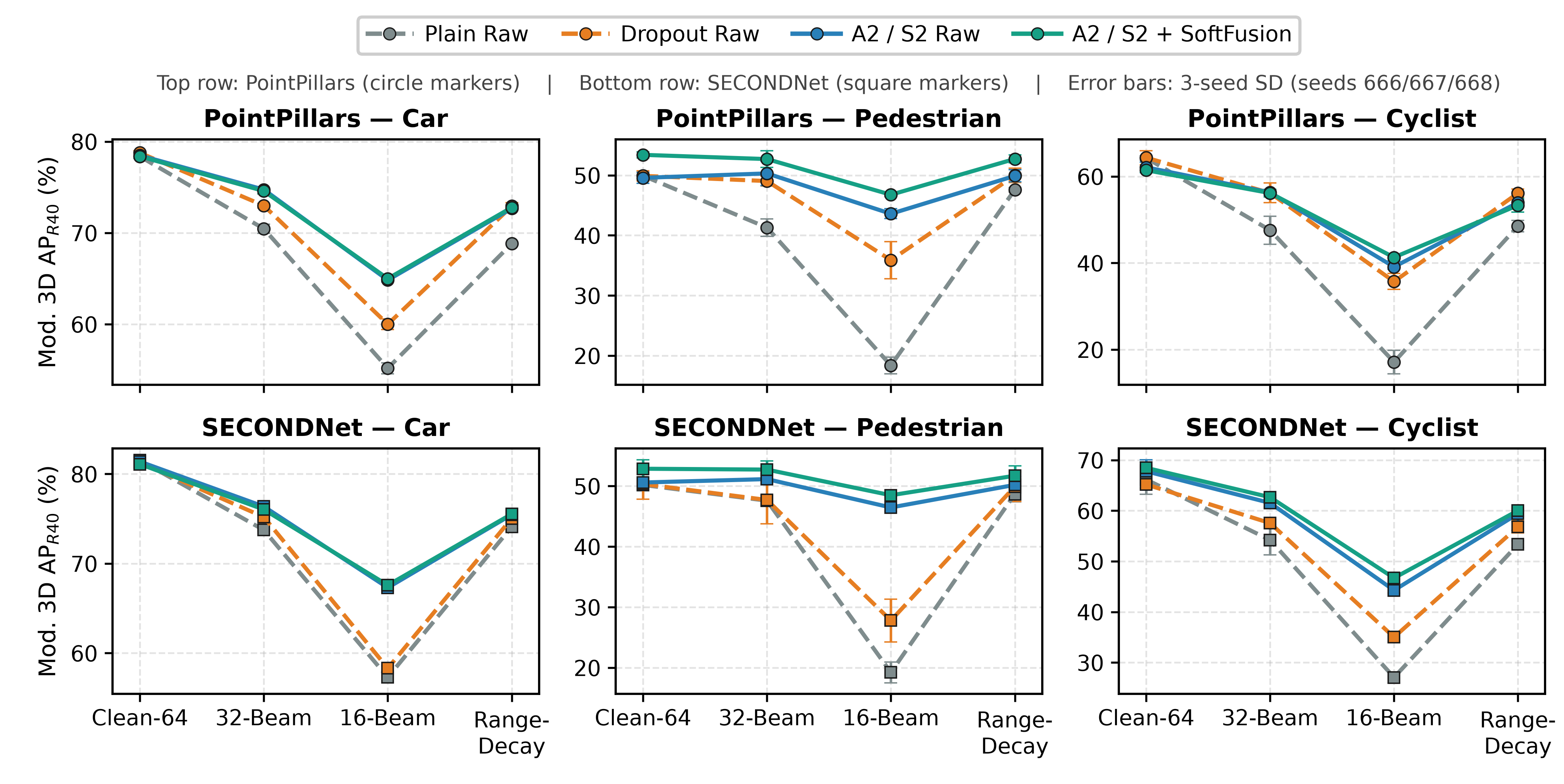}
  \caption{Full 3,769-frame KITTI validation Moderate 3D $\text{AP}_{R40}$ across Clean-64, 32-Beam, 16-Beam, and Range-Decay regimes for PointPillars (top, 3-seed mean$\pm$SD) and SECONDNet (bottom, 3-seed mean$\pm$SD). Structured training (\texttt{A2\_nofilter}) with zero-retraining \texttt{SoftFusion\_2D} leads all 16-beam conditions and all SECONDNet sparse regimes, while Uniform Dropout remains higher on PointPillars Range-Decay Car ($72.92$ vs.\ $72.78$\,pp) and Cyclist ($56.14$ vs.\ $53.34$\,pp).}
  \label{fig:ood_ap}
\end{figure*}

\subsection{Mixed Structured Scan-Line Training Without Filtering}
During training on the 3,712 KITTI train frames, \texttt{A2\_nofilter} (and SECONDNet \texttt{S2}) applies point thinning with probability $p_{\text{trig}} = 0.5$ per frame. Triggered frames choose equally ($0.5/0.5$) between:
\begin{itemize}
  \item \textbf{Uniform branch:} Random per-point keep probability $\rho \sim \mathcal{U}[0.25, 1.0]$;
  \item \textbf{Structured scan-line branch:} Equal choice ($0.5/0.5$) between stride $s=2$ (32-beam) and stride $s=4$ (16-beam) subsampling with a uniformly sampled phase offset $\phi \in \{0, \dots, s-1\}$, keeping points satisfying $(\text{ring\_id} \bmod s) = \phi$.
\end{itemize}
To remain fully compatible with GT database copy-paste augmentation, donor ring IDs are recovered offline from raw source frames via exact CPU box-membership matching and copied alongside \texttt{xyzi} during GT sampling. The temporary \texttt{ring\_id} column is stripped immediately before voxelization, keeping network inputs 4-dimensional and parameter counts identical ($4.83$\,M for PointPillars, $5.33$\,M for SECONDNet). Crucially, all GT annotations are preserved even when thinning reduces an instance below 5 points (\texttt{removed\_gt} $= 0$), avoiding supervision starvation on small Cyclists and distant Pedestrians.

\subsection{Zero-Retraining Cross-Modal Soft Gating}
Given raw 3D detections $\{b_j^{\text{3D}}, c_j, s_j^{\text{3D}}\}$ and pretrained COCO~\cite{lin2014coco} 2D image detections on rectified \texttt{image\_2} (MobileNetV3-Large FPN~\cite{howard2019mobilenetv3,ren2015faster}, score floor $0.05$):

\textbf{1) Exact Homogeneous Projection:} Each predicted 3D box's 8 corners in LiDAR coordinates are transformed via $R_0^{\text{rect}} T_{\text{velo}}^{\text{cam}}$. Rather than dropping boxes partially behind the camera plane, cuboid edges crossing $z_{\text{cam}} = 0.1$\,m are linearly interpolated onto the near plane and projected via full $3 \times 4$ matrix $P_2$, then clipped to image dimensions $(W,H)$ to obtain 2D axis-aligned projected box $\hat{b}_j^{\text{2D}}$.

\textbf{2) Asymmetric COCO-to-KITTI Mapping:} Because COCO lacks a \textit{Cyclist} class, we map COCO \texttt{car} ($3$) directly to KITTI \textit{Car}, and greedily pair COCO \texttt{person} ($1$) and \texttt{bicycle} ($2$) one-to-one in descending joint score $\sqrt{s_p s_b}$ when: (i) person vertical center is no lower than bicycle center ($y_p^c \le y_b^c$), (ii) horizontal offset satisfies $|x_p^c - x_b^c| \le 0.75\,w_b$, and (iii) intersection over $\min(\text{area}_p, \text{area}_b) \ge 0.05$. Paired hypotheses form \textit{Cyclist} union boxes; paired persons remain \textit{Pedestrian} candidates with score penalized by $0.25\times$ to discourage rider--pedestrian double counting.

\textbf{3) Soft Gating vs.\ Hard Veto:} For valid projected boxes, we compute maximum class-consistent 2D IoU with mapped 2D boxes, $\text{IoU}_j = \max_k \text{IoU}(\hat{b}_j^{\text{2D}}, d_k)$, selecting score $s_k^{\text{2D}}$ (with $e_j = \text{IoU}_j \cdot s_k^{\text{2D}} = 0$ if unmatched). While \texttt{HardVeto\_2D} discards unmatched boxes ($\text{IoU}_j = 0$), \texttt{SoftFusion\_2D} preserves every LiDAR hypothesis via:
\begin{equation}
  s_j^{\text{soft}} = s_j^{\text{3D}} \cdot \left(0.25 + 0.75\,e_j\right).
\end{equation}
The $0.25$ soft floor suppresses unsupported LiDAR FPs relative to visually confirmed detections without ever collapsing maximum recall when camera evidence is absent or mismatched.

\section{Experimental Setup}
All training runs use FP32 on KITTI \texttt{train} (3,712 frames) for 80 epochs ($74,240$ updates, batch size 4, \texttt{adam\_onecycle}, peak LR $0.003$, gradient clip $10.0$), evaluating only the final epoch-80 checkpoint without validation-set checkpoint selection. Within each seed, \texttt{Plain}, \texttt{Uniform Dropout}, and \texttt{A2\_nofilter} (\texttt{S0}, \texttt{S1}, \texttt{S2} for SECONDNet) share bit-identical initial weights. Both PointPillars and SECONDNet are replicated identically across three training seeds ($666, 667, 668$, totaling 18 frozen models), reporting 3-seed sample mean$\pm$SD ($\text{ddof}=1$).

All full-split evaluations use all 3,769 KITTI \texttt{val} frames (7,874 Car, 1,739 Pedestrian, 544 Cyclist Moderate GTs) across 45 raw drives with zero train-drive overlap. We report KITTI Moderate 3D $\text{AP}_{R40}$ (IoU $0.7/0.5/0.5$), maximum achievable strict recall (\texttt{MaxRecall}), 10-bin Expected Calibration Error (ECE), and \texttt{FP@R} (exact minimum FP along saved-score events reaching the same-seed, same-condition \texttt{Plain Raw} $\text{score}\ge 0.3$ TP count, marked \texttt{N/A} if unreachable). For \texttt{TempScale\_OOF}~\cite{guo2017calibration}, a 1-parameter scalar temperature $T$ is fit per (model, class, fold) exclusively on clean predictions from the other two drive-disjoint folds and transferred zero-refit to all OOD conditions.

Inference latency benchmarks are measured in PyTorch~\cite{paszke2019pytorch} at batch size $1$ on a single NVIDIA RTX~3060 12\,GB GPU across 100 frames $\times 3$ repeats after 10 warmup frames with synchronized CUDA timers, comparing FP32 Faster R-CNN MobileNetV3-Large FPN (800\,px)~\cite{howard2019mobilenetv3,ren2015faster}, its FP16 AMP variant, Faster R-CNN MobileNetV3-Large 320\,px, and SSDLite320~\cite{liu2016ssd}. All code paths cross-check against upstream OpenPCDet \texttt{keval.eval\_class} ($< 2.84 \times 10^{-14}$ max diff).

\section{Results and Mechanistic Analysis}

\subsection{Full 3,769-Frame Multi-Architecture Robustness}
Table~\ref{tab:main_3769} and Fig.~\ref{fig:ood_ap} summarize the complete 3,769-frame benchmark. Expanding evaluation from prior 500-frame subsets (74 Cyclists) to all 3,769 frames (544 Cyclists) tightens PointPillars 3-seed variance sharply (16-beam Cyclist SD drops to $0.55$\,pp) and confirms that \texttt{A2\_nofilter} achieves consistent 16-beam dominance over both Plain and Uniform Dropout: on 16-beam PointPillars, \texttt{A2\_nofilter Raw} lifts accuracy over Uniform Dropout by $+4.84$ / $+7.71$ / $+3.40$\,pp (all $3/3$ seeds positive) and over Plain Raw by $+9.65$ / $+25.22$ / $+21.99$\,pp. However, we also report an important negative result against our pre-specified PointPillars acceptance gates (overall arm pass: fail): PointPillars \texttt{A2\_nofilter} fails both the Clean-64 Cyclist gate vs.\ Plain ($-2.17$\,pp, $64.27 \to 62.10$\,pp, $0/3$ seeds; threshold $\ge -0.5$\,pp) and the 500-frame Uniform-25\% Cyclist gate vs.\ Uniform Dropout ($-2.61$\,pp, $1/3$ seeds; threshold $\ge -1.0$\,pp), and trails Uniform Dropout on full 3,769-frame Range-Decay Cyclists by $-2.19$\,pp. By contrast, SECONDNet \texttt{S2\_A2\_nofilter} avoids clean Cyclist degradation entirely ($+1.62$\,pp vs.\ Plain).

\input{tables/tab1_main_3769}

\subsection{Why 3D Sparse Voxels Gain \texorpdfstring{2--3$\times$}{2--3x} More from Structured Beams}
A central cross-architecture finding emerges on 16-beam SECONDNet (Table~\ref{tab:main_3769}): while uniform point dropout substantially rescues 16-beam PointPillars Cars ($55.18 \to 60.00$\,pp), it yields only $+1.01$\,pp on 16-beam SECONDNet Cars ($57.29 \to 58.31$\,pp). In contrast, replacing half of triggered dropout frames with structured 32/16-beam thinning (\texttt{S2\_A2\_nofilter}) jumps 16-beam SECONDNet to $67.30\pm0.05$ / $46.45\pm0.60$ / $44.27\pm0.53$\,pp ($+9.00$ / $+18.66$ / $+9.27$\,pp over \texttt{S1\_uniform\_dropout}, all $3/3$ seeds), while sharply compressing cross-seed variance (16-beam Pedestrian SD drops from $3.55$ under \texttt{S1} to $0.60$ under \texttt{S2}).

A plausible mechanistic hypothesis for this empirical gap lies in backbone discretization: 2D BEV pillars collapse height into a single grid cell, so uniform random thinning lowers per-pillar point counts without altering 2D spatial support, whereas SECONDNet operates on $0.1$\,m vertical 3D sparse voxels where periodic vertical beam elimination removes entire elevation bands and may disrupt vertical submanifold-convolution neighborhoods unless the backbone explicitly trains on periodic scan-line gaps. Direct voxel-connectivity ablation is left to future work; our cross-architecture outcomes are consistent with this hypothesis. Remarkably, SECONDNet \texttt{S2\_A2\_nofilter} simultaneously improves Clean-64 Cyclist AP ($66.15 \to 67.77$\,pp, $+1.62$\,pp vs.\ \texttt{S0} and $+2.60$\,pp vs.\ \texttt{S1}), showing no sparsity--clean trade-off under 3D sparse convolutions.

\subsection{Supervision Policy Ablation: Keeping \texorpdfstring{$<5$}{<5}-Point Targets}
Table~\ref{tab:supervision_ablation} isolates how ground-truth supervision policy affects rare Cyclists under identical seed-666 initialization. Both hard $<5$-point GT deletion during thinned training frames (\texttt{A1}, \texttt{A2\_cached}) and target-assigner ignore masking (\texttt{A2\_ignore}) reduce clean Cyclist accuracy by $-2.57$ to $-3.25$\,pp relative to \texttt{Plain} ($63.86 \to 60.97$ / $60.61$ / $61.29$\,pp). Simply retaining all unmodified GT boxes (\texttt{A2\_nofilter}) recovers $+2.43$\,pp over \texttt{A2\_cached} on Clean-64 Cyclist (3,769 frames, $60.61 \to 63.04$\,pp) and leads 32-beam Car/Cyclist on the 500-frame ablation split ($74.73$ / $58.10$\,pp) while preserving strong 16-beam gains ($64.06$ / $38.53$ / $38.17$\,pp, 500 frames). Crucially, however, it does not eliminate the clean Cyclist gap on PointPillars: on seed 666 it remains $-0.82$\,pp below \texttt{Plain} ($63.86$\,pp), and across all three seeds (Table~\ref{tab:main_3769}) it drops $-2.17$\,pp below Plain ($0/3$ seeds). The seed-666 comparison supports a partial recovery from retaining all GT, but the residual PointPillars clean-domain loss cannot be assigned to a single mechanism by this ablation. Interactions among structured augmentation, GT sampling, supervision, and model architecture remain possible explanations.

\input{tables/tab2_supervision_ablation}

\subsection{Soft Fusion vs.\ Hard Veto and Temperature Scaling}
Table~\ref{tab:posthoc_ablation} and Fig.~\ref{fig:ablation_recall} compare four zero-retraining post-processing strategies on top of \texttt{A2\_nofilter} / \texttt{S2\_A2\_nofilter}:

\begin{figure*}[t]
  \centering
  \includegraphics[width=0.69\textwidth]{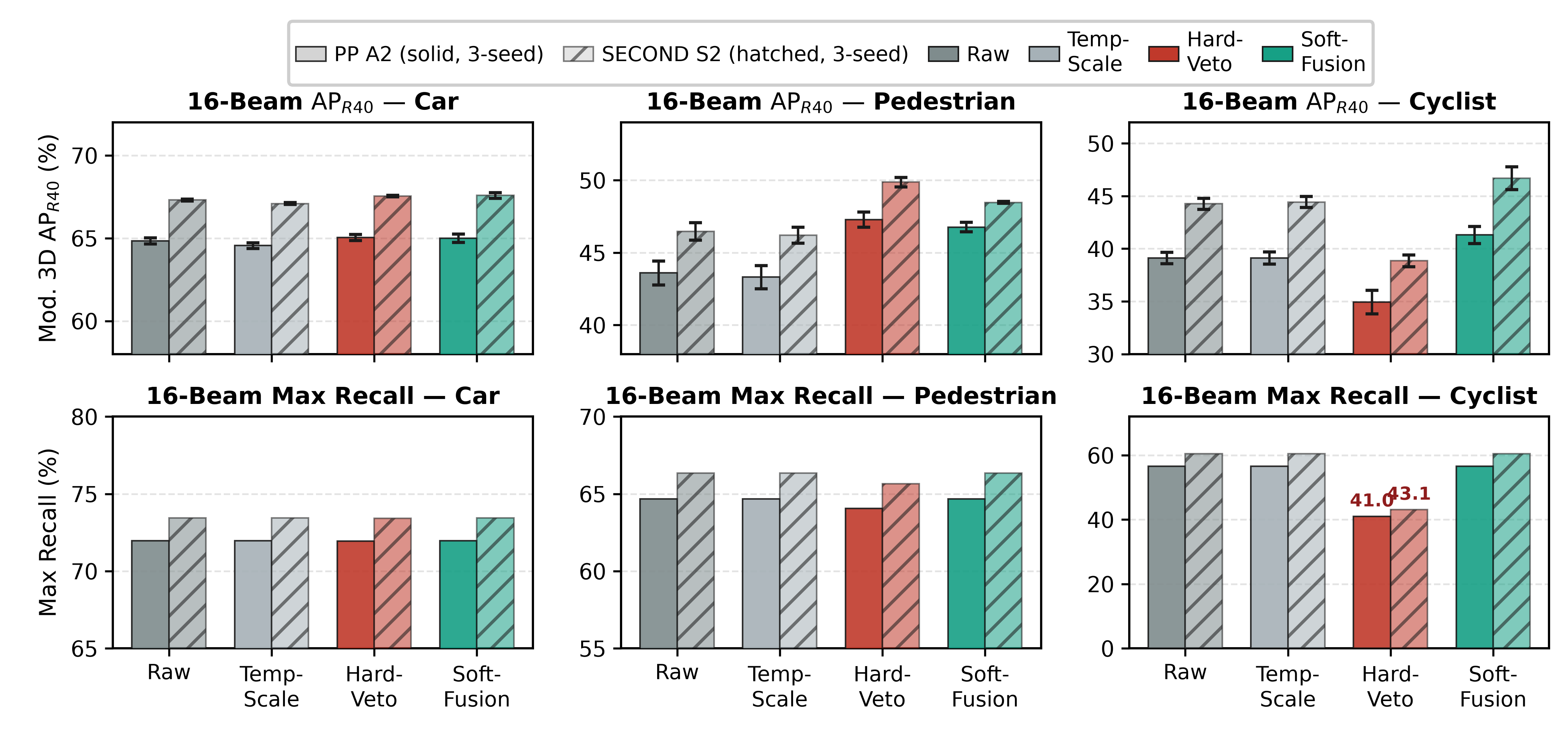}
  \caption{Post-processing ablation on 16-beam full 3,769 frames. \texttt{HardVeto\_2D} severely truncates Cyclist maximum recall (bottom right), whereas \texttt{SoftFusion\_2D} retains 100\% of the LiDAR recall ceiling while boosting $\text{AP}_{R40}$ (top).}
  \label{fig:ablation_recall}
\end{figure*}

\begin{figure*}[t]
  \centering
  \includegraphics[width=0.69\textwidth]{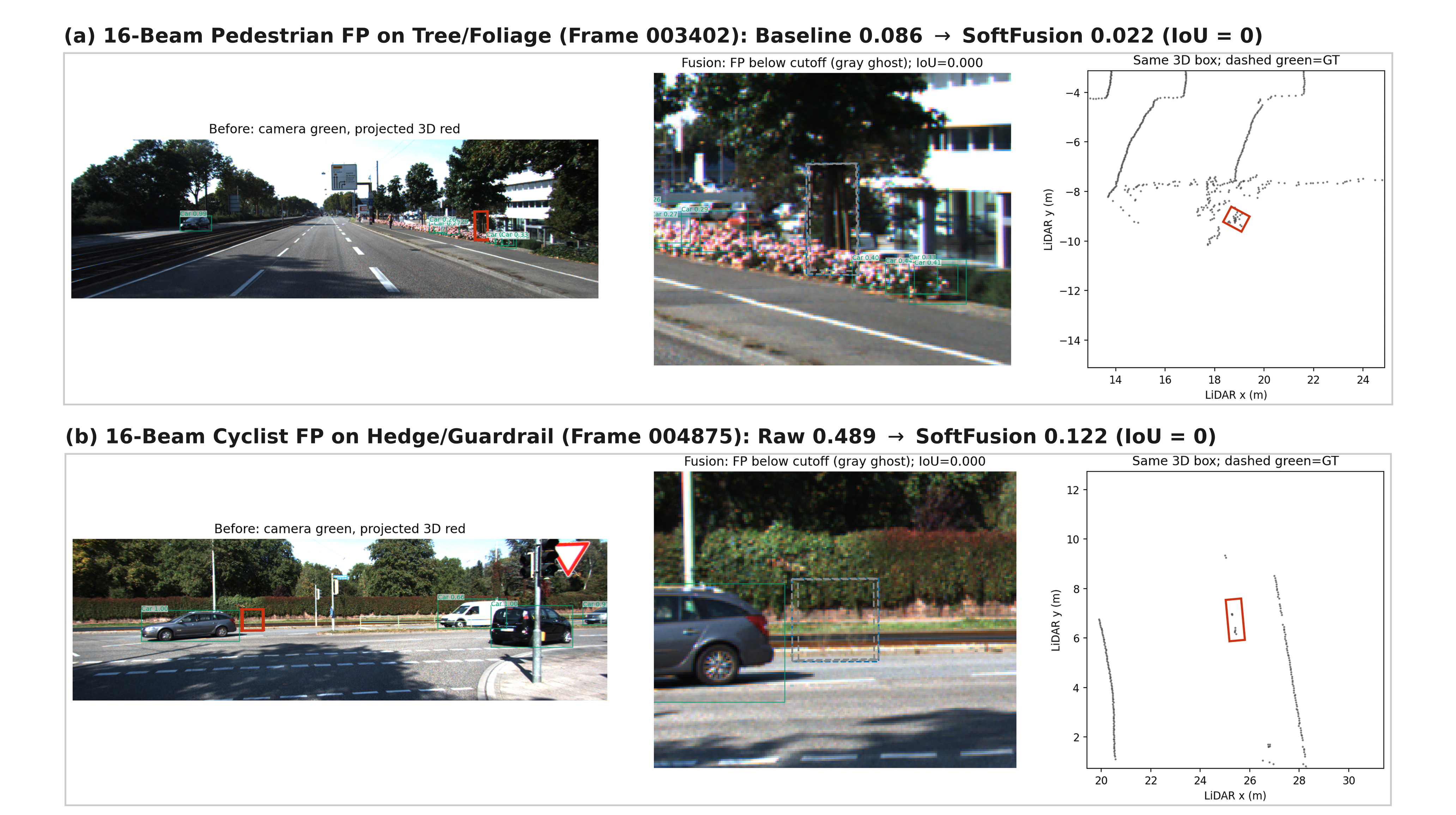}
  \caption{Qualitative 16-beam false-positive suppression examples (PointPillars seed-666 diagnostic fusion cases, Uniform Dropout arm). Frame \texttt{003402} (a, geometry-calibrated baseline) and frame \texttt{004875} (b, raw baseline) illustrate how the $0.25\times$ soft floor demotes unsupported roadside tree/foliage and hedge/guardrail candidates ($\text{IoU}=0$, dashed gray boxes) below matched-recall cutoffs without hard-vetoing valid detections.}
  \label{fig:qualitative_fp}
\end{figure*}

\input{tables/tab3_posthoc_ablation}

\begin{figure}[!t]
  \centering
  \includegraphics[width=0.66\columnwidth]{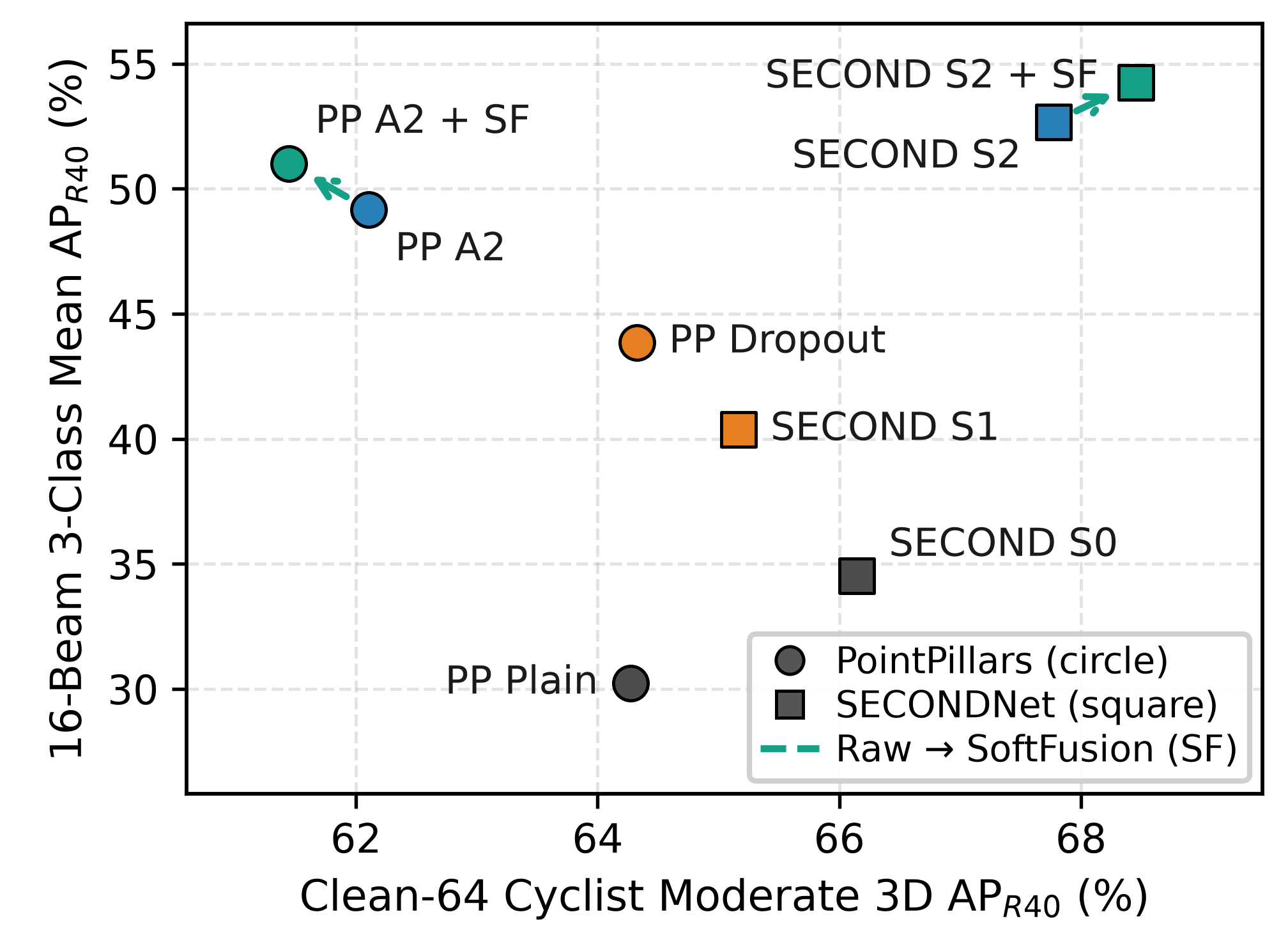}
  \caption{Clean Cyclist AP vs.\ 16-beam 3-class mean AP (3-seed mean, 3,769 frames) across models and fusion. \texttt{SoftFusion\_2D} lifts both metrics cleanly for SECONDNet and lifts 16-beam PP, while showing a $-0.66$\,pp Clean-64 Cyclist difference on PointPillars.}
  \label{fig:cyclist_recovery}
\end{figure}

\begin{enumerate}
  \item \textbf{Temperature Scaling (\texttt{TempScale\_OOF}) fails to improve detection ranking:} Although fold-held-out temperature scaling reduces ECE on Pedestrians and Cyclists ($0.181 \to 0.044$), its AP changes remain within $[-0.46, +0.18]$\,pp across all four conditions ($[-0.46, +0.15]$\,pp in Table~\ref{tab:posthoc_ablation}) because strictly monotone logit scaling cannot reorder false-positive clusters within a drive fold.
  \item \textbf{Hard 2D Veto (\texttt{HardVeto\_2D}) collapses Cyclist recall:} Discarding candidates without a mapped 2D box drops Clean-64 Cyclist maximum recall from $80.1\%$ to $47.1\%$ on PointPillars ($-19.60$\,pp AP) and from $83.0\%$ to $48.4\%$ on SECONDNet ($-21.96$\,pp AP, $67.77 \to 45.81$), rendering \texttt{FP@R} unreachable (\texttt{N/A}). Even on 16-beam Cyclists, \texttt{SoftFusion\_2D} beats \texttt{HardVeto\_2D} by $+6.36$\,pp (PP) and $+7.83$\,pp (SECONDNet, $3/3$ seeds).
  \item \textbf{Soft Fusion (\texttt{SoftFusion\_2D}) delivers ranking, FP, and calibration gains simultaneously:} Preserving 100\% of \texttt{MaxRecall}, \texttt{SoftFusion\_2D} cuts Clean Pedestrian \texttt{FP@R} relative to structured-training Raw by $46.1\%$ on PointPillars ($3799 \to 2046$) and $28.8\%$ on SECONDNet ($2334 \to 1662$, $-1,453$ FPs vs.\ \texttt{S0\_plain}), cuts 16-beam Pedestrian \texttt{FP@R} by $28.8\%$ on PP relative to structured-training Raw ($268 \to 191$), and cuts Car ECE by more than half across both architectures ($0.185 \to 0.080$ clean and $0.177 \to 0.070$ 16-beam on PP; $0.178 \to 0.081$ and $0.169 \to 0.071$ on SECONDNet)---substantially outperforming dedicated temperature scaling on Car calibration. Fig.~\ref{fig:qualitative_fp} illustrates two diagnostic 16-beam cases where unsupported tree/foliage and hedge/guardrail false positives receive zero 2D overlap and are demoted below matched-recall cutoffs via the $0.25\times$ floor. On SECONDNet \texttt{S2}, \texttt{SoftFusion\_2D} in Table~\ref{tab:main_3769} achieves the highest AP among the four compared training/fusion arms across all Cyclist, Pedestrian, 16-beam Car, and Range-Decay Car conditions, reaching $68.45\pm1.11$\,pp on Clean-64 Cyclists (halving SD from $2.28$ to $1.11$) and $67.58\pm0.17$ / $48.47\pm0.08$ / $46.69\pm1.07$\,pp on 16-beam scans (16-beam Pedestrian SD drops to $0.08$).
  \item \textbf{Honest Clean Cyclist Boundary (Fig.~\ref{fig:cyclist_recovery}):} Unlike SECONDNet ($67.77 \to 68.45$\,pp), on Clean-64 Cyclists, soft fusion changes PointPillars \texttt{A2\_nofilter} AP from $62.10$ to $61.44$\,pp ($-0.66$\,pp, $1/3$ seeds). Missed person--bicycle associations are a plausible contributor, but this experiment does not isolate their causal share. A 2D detector with a native \textit{Cyclist} class is a follow-up hypothesis that requires direct evaluation.
\end{enumerate}

\subsection{Edge-GPU Latency Breakdown and 2D Pareto Frontier}
\begin{figure*}[!t]
  \centering
  \includegraphics[width=0.69\textwidth]{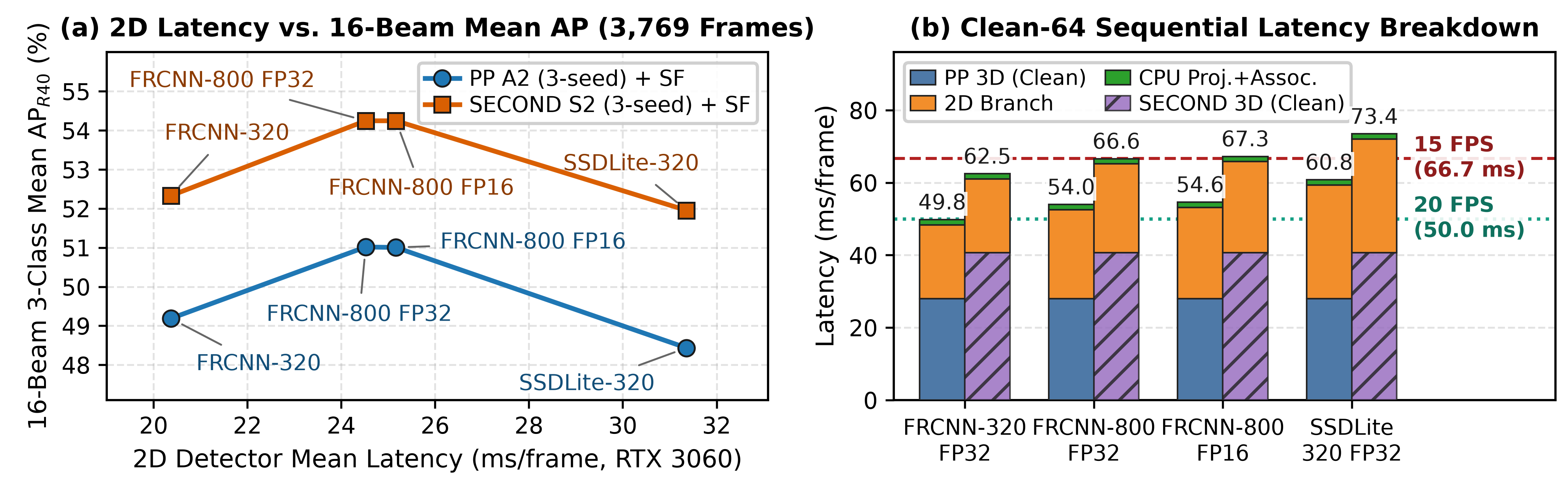}
  \caption{Left: 2D detector latency vs.\ 16-beam 3-class mean AP Pareto over 3,769 frames. Right: Sequential component breakdown on RTX~3060 12\,GB.}
  \label{fig:latency_pareto}
\end{figure*}

\input{tables/tab4_latency_pareto}

Table~\ref{tab:latency_pareto} and Fig.~\ref{fig:latency_pareto} quantify real-time deployability on an RTX~3060 12\,GB GPU at batch size 1. CPU homogeneous projection ($0.88$\,ms) and greedy association ($0.56$\,ms) add just $1.44$\,ms mean overhead ($3.66$\,ms P95). Comparing four torchvision 2D branches exposes a counterintuitive hardware Pareto frontier:
\begin{itemize}
  \item \texttt{FRCNN-MV3-800 FP32} ($24.52$\,ms) is strictly Pareto-optimal, achieving the highest 3-class mean AP across every regime ($64.41\%$ clean / $51.02\%$ 16-beam on PP; $67.46\pm0.65\%$ clean / $54.24\pm0.42\%$ 16-beam on SECOND).
  \item Wrapping \texttt{FRCNN-MV3-800} in FP16 AMP provides no speedup at batch size 1 ($25.17$\,ms vs.\ $24.52$\,ms) because MobileNetV3 depthwise convolutions and RoI stages are launch/bandwidth-bound rather than TensorCore GEMM-bound.
  \item \texttt{FRCNN-MV3-320} saves $4.15$\,ms ($20.37$\,ms) at the cost of $-1.43$ to $-1.91$\,pp mean AP due to small-object resolution loss, while \texttt{SSDLite-320} is both slower ($31.36$\,ms due to dense eager anchor decoding) and less accurate.
\end{itemize}
Even under strictly sequential single-stream execution ($T_{3\text{D}} + T_{2\text{D}} + T_{\text{fus}}$), PointPillars + FRCNN-800 runs at $50.7$--$54.0$\,ms ($18.5$--$19.7$\,FPS) and SECOND + FRCNN-800 runs at $61.8$--$66.6$\,ms ($15.0$--$16.2$\,FPS), comfortably exceeding standard 10\,Hz ($100$\,ms) rotating LiDAR acquisition budgets. An analytical parallel upper bound $\max(T_{3\text{D}}, T_{2\text{D}}) + T_{\text{fus}}$ yields $26.2$--$29.4$\,ms ($34.0$--$38.2$\,FPS) for PointPillars, subject to multi-stream GPU contention testing on target hardware.

\section{Limitations and Methodological Validity}
Several boundaries should be observed when interpreting these findings: (1) Both PointPillars and SECONDNet report sample mean$\pm$SD across 3 paired training seeds ($666, 667, 668$), which quantifies initialization stability without supporting formal asymptotic frequentist $p$-value significance claims. (2) All evaluations reuse the 3,769-frame KITTI development validation split rather than an unseen blind test benchmark. (3) Subsampled 32/16-beam scans preserve HDL-64E elevation beam angles and optical properties rather than independent VLP-16 or HDL-32E physical acquisitions, and \texttt{range\_decay} is a simplified Bernoulli proxy. (4) While zero KITTI parameters are fit for fusion, pretrained COCO weights incorporate external 2D supervision. (5) Analytical parallel latency estimates assume separate-process or dual-accelerator overlap without GPU contention measurements. (6) On PointPillars specifically, \texttt{A2\_nofilter} fails two pre-specified Cyclist gates (Clean-64 vs.\ Plain $-2.17$\,pp, $0/3$ seeds; 500-frame Uniform-25\% vs.\ Uniform Dropout $-2.61$\,pp, $1/3$ seeds), and under \texttt{SoftFusion\_2D} the Clean-64 Cyclist difference from Plain Raw reaches $-2.83$\,pp; thus our clean-domain zero-cost conclusion applies to SECONDNet, not unconditionally to PointPillars. (7) Our vertical voxel-connectivity explanation for the SECONDNet--PointPillars asymmetry is a mechanistic hypothesis consistent with cross-architecture results rather than a direct internal voxel-connectivity measurement.

\section{Conclusion}
We presented a training-and-inference pipeline for LiDAR 3D object detection under simulated beam sparsity that leaves the 3D detector architecture unmodified (while adding a pretrained 2D camera branch and lightweight CPU gating for cross-modal fusion). On 3-seed means across all 3,769 KITTI validation frames with HDL-64E-subsampled 32/16-beam scans, structured training yields substantial 16-beam gains on both architectures over Uniform Dropout and Plain Raw, with a documented Clean-64 Cyclist cost on PointPillars ($-2.17$\,pp vs.\ Plain Raw, failing our pre-specified $-0.5$\,pp gate) and a gain on SECONDNet ($+1.62$\,pp vs.\ \texttt{S0\_plain} Raw). Soft fusion preserves the measured candidate recall ceiling and reduces Clean-64 Pedestrian FP@R relative to structured-training Raw by $46.1\%$ on PointPillars and $28.8\%$ on SECONDNet, while the tested sequential pipeline runs at 15.0--19.7\,FPS on an RTX~3060.

\bibliographystyle{IEEEtran}
\bibliography{references}

\end{document}

%% file: tables/tab1_main_3769.tex
\begin{table*}[t]
\centering
\caption{Full 3,769-frame KITTI validation Moderate 3D $\text{AP}_{R40}$ (\%) across four physical sparsity regimes. Both PointPillars (PP) and SECONDNet report 3-seed sample mean$\pm$SD ($\text{ddof}=1$, seeds 666/667/668). $\Delta_{\text{Arm}} = \text{A2\_nofilter} - \text{Uniform Dropout}$; $\Delta_{\text{Tot}} = (\text{A2\_nofilter} + \text{SoftFusion}) - \text{Plain}$.}
\label{tab:main_3769}
\setlength{\tabcolsep}{4.3pt}
\renewcommand{\arraystretch}{1.12}
\resizebox{\textwidth}{!}{%
\begin{tabular}{llccccccc}
\toprule
\textbf{Architecture} & \textbf{Condition} & \textbf{Class} & \textbf{Plain Raw} & \textbf{Dropout Raw} & \textbf{A2\_nofilter Raw} & \textbf{A2 + SoftFusion} & $\Delta_{\text{Arm}}$ & $\Delta_{\text{Tot}}$ \\
\midrule
 \multirow{12}{*}{PointPillars (3-seed)} & \multirow{3}{*}{Clean-64} & Car & 78.37$\pm$0.20 & \textbf{78.77$\pm$0.23} & 78.48$\pm$0.23 & 78.38$\pm$0.23 & $-$0.28 & $+$0.01 \\
  &  & Ped. & 49.92$\pm$0.66 & 49.90$\pm$0.84 & 49.57$\pm$0.94 & \textbf{53.39$\pm$0.50} & $-$0.33 & $+$3.47 \\
  &  & Cyc. & 64.27$\pm$0.49 & \textbf{64.33$\pm$1.61} & 62.10$\pm$1.23 & 61.44$\pm$0.50 & $-$2.22 & $-$2.83 \\
\cmidrule(lr){2-9}
  & \multirow{3}{*}{32-Beam} & Car & 70.45$\pm$0.50 & 72.98$\pm$0.25 & \textbf{74.74$\pm$0.18} & 74.58$\pm$0.32 & $+$1.76 & $+$4.14 \\
  &  & Ped. & 41.30$\pm$1.46 & 49.04$\pm$0.85 & 50.31$\pm$2.04 & \textbf{52.69$\pm$1.39} & $+$1.27 & $+$11.39 \\
  &  & Cyc. & 47.58$\pm$3.22 & 56.18$\pm$2.28 & \textbf{56.29$\pm$0.70} & 56.15$\pm$0.85 & $+$0.12 & $+$8.57 \\
\cmidrule(lr){2-9}
  & \multirow{3}{*}{16-Beam} & Car & 55.18$\pm$0.60 & 60.00$\pm$0.58 & 64.83$\pm$0.18 & \textbf{64.99$\pm$0.25} & $+$4.84 & $+$9.81 \\
  &  & Ped. & 18.37$\pm$1.36 & 35.88$\pm$3.08 & 43.59$\pm$0.82 & \textbf{46.76$\pm$0.33} & $+$7.71 & $+$28.39 \\
  &  & Cyc. & 17.12$\pm$2.68 & 35.71$\pm$1.84 & 39.10$\pm$0.55 & \textbf{41.30$\pm$0.81} & $+$3.40 & $+$24.18 \\
\cmidrule(lr){2-9}
  & \multirow{3}{*}{Range-Decay} & Car & 68.81$\pm$0.08 & \textbf{72.92$\pm$0.41} & 72.67$\pm$0.17 & 72.78$\pm$0.23 & $-$0.25 & $+$3.97 \\
  &  & Ped. & 47.60$\pm$0.37 & 49.98$\pm$1.21 & 49.89$\pm$1.01 & \textbf{52.71$\pm$0.65} & $-$0.08 & $+$5.11 \\
  &  & Cyc. & 48.54$\pm$1.29 & \textbf{56.14$\pm$0.99} & 53.95$\pm$0.68 & 53.34$\pm$1.57 & $-$2.19 & $+$4.80 \\
\midrule
 \multirow{12}{*}{SECONDNet (3-seed)} & \multirow{3}{*}{Clean-64} & Car & \textbf{81.52$\pm$0.06} & 81.28$\pm$0.27 & 81.38$\pm$0.21 & 81.09$\pm$0.08 & $+$0.10 & $-$0.43 \\
  &  & Ped. & 50.17$\pm$1.00 & 50.32$\pm$2.48 & 50.58$\pm$0.74 & \textbf{52.85$\pm$1.49} & $+$0.25 & $+$2.68 \\
  &  & Cyc. & 66.15$\pm$2.94 & 65.17$\pm$0.75 & 67.77$\pm$2.28 & \textbf{68.45$\pm$1.11} & $+$2.60 & $+$2.31 \\
\cmidrule(lr){2-9}
  & \multirow{3}{*}{32-Beam} & Car & 73.74$\pm$0.09 & 75.19$\pm$0.31 & \textbf{76.36$\pm$0.07} & 76.03$\pm$0.11 & $+$1.17 & $+$2.29 \\
  &  & Ped. & 47.57$\pm$0.84 & 47.69$\pm$3.94 & 51.13$\pm$0.73 & \textbf{52.71$\pm$1.44} & $+$3.44 & $+$5.13 \\
  &  & Cyc. & 54.21$\pm$2.97 & 57.54$\pm$0.75 & 61.52$\pm$0.85 & \textbf{62.65$\pm$0.43} & $+$3.98 & $+$8.44 \\
\cmidrule(lr){2-9}
  & \multirow{3}{*}{16-Beam} & Car & 57.29$\pm$0.60 & 58.31$\pm$0.27 & 67.30$\pm$0.05 & \textbf{67.58$\pm$0.17} & $+$9.00 & $+$10.29 \\
  &  & Ped. & 19.23$\pm$1.70 & 27.79$\pm$3.55 & 46.45$\pm$0.60 & \textbf{48.47$\pm$0.08} & $+$18.66 & $+$29.24 \\
  &  & Cyc. & 27.06$\pm$1.04 & 35.00$\pm$0.98 & 44.27$\pm$0.53 & \textbf{46.69$\pm$1.07} & $+$9.27 & $+$19.63 \\
\cmidrule(lr){2-9}
  & \multirow{3}{*}{Range-Decay} & Car & 74.10$\pm$0.16 & 75.04$\pm$0.64 & 75.46$\pm$0.37 & \textbf{75.53$\pm$0.21} & $+$0.42 & $+$1.43 \\
  &  & Ped. & 48.66$\pm$1.31 & 49.90$\pm$2.43 & 50.18$\pm$1.38 & \textbf{51.69$\pm$1.64} & $+$0.28 & $+$3.03 \\
  &  & Cyc. & 53.36$\pm$0.69 & 56.80$\pm$1.17 & 59.40$\pm$1.60 & \textbf{60.02$\pm$0.93} & $+$2.60 & $+$6.66 \\
\bottomrule
\end{tabular}%
}
\end{table*}

%% file: tables/tab2_supervision_ablation.tex
\begin{table*}[t]
\centering
\caption{Supervision policy ablation on PointPillars ($\text{seed}=666$, identical initial weights and optimization budget). All sparsified arms share identical scan-line/uniform sampling draws where applicable, isolating how $<5$-point GT supervision handles rare Cyclists. Clean-64 uses all 3,769 val frames; Uniform-25\%, 32-Beam, and 16-Beam use the fixed 500-frame benchmark (Uniform-25\% averaged over 3 mask seeds). Metrics are Moderate 3D $\text{AP}_{R40}$ (\%).}
\label{tab:supervision_ablation}
\setlength{\tabcolsep}{4.8pt}
\renewcommand{\arraystretch}{1.12}
\resizebox{\textwidth}{!}{%
\begin{tabular}{llcccccc}
\toprule
\textbf{Condition} & \textbf{Class} & \textbf{Plain} & \textbf{Uniform Dropout} & \textbf{A1 (Uniform+Filter)} & \textbf{A2\_cached (Mix+Filter)} & \textbf{A2\_ignore (Mix+Ignore)} & \textbf{A2\_nofilter (Ours)} \\
\midrule
\multirow{3}{*}{Clean-64 (3,769)}
 & Car & 78.28 & \textbf{78.96} & 78.69 & 78.51 & 78.56 & 78.29 \\
 & Ped. & 49.16 & 49.47 & \textbf{51.05} & 49.07 & 48.21 & 49.97 \\
 & Cyc. & 63.86 & \textbf{65.53} & 60.97 & 60.61 & 61.29 & 63.04 \\
\midrule
\multirow{3}{*}{Uniform-25\% (500)}
 & Car & 52.56 & 64.76 & \textbf{65.27} & 64.58 & 64.89 & 64.71 \\
 & Ped. & 22.86 & 40.08 & 42.03 & \textbf{42.10} & 42.07 & 39.90 \\
 & Cyc. & 13.60 & 31.04 & 30.63 & 31.13 & \textbf{32.40} & \textbf{32.40} \\
\midrule
\multirow{3}{*}{32-Beam (500)}
 & Car & 70.49 & 73.01 & 72.89 & 73.62 & 74.45 & \textbf{74.73} \\
 & Ped. & 40.03 & 45.65 & \textbf{49.65} & 49.08 & 48.11 & 48.81 \\
 & Cyc. & 57.24 & 53.10 & 53.65 & 53.88 & 56.05 & \textbf{58.10} \\
\midrule
\multirow{3}{*}{16-Beam (500)}
 & Car & 53.86 & 59.99 & 59.02 & \textbf{64.93} & 64.43 & 64.06 \\
 & Ped. & 20.47 & 36.65 & 37.74 & \textbf{39.52} & 38.93 & 38.53 \\
 & Cyc. & 18.74 & 31.79 & 33.94 & 39.53 & \textbf{40.00} & 38.17 \\
\bottomrule
\end{tabular}%
}
\end{table*}

%% file: tables/tab3_posthoc_ablation.tex
\begin{table*}[t]
\centering
\caption{Zero-training post-processing baseline comparison on all 3,769 KITTI val frames using A2\_nofilter (PP 3-seed mean) and S2\_A2\_nofilter (SECONDNet 3-seed mean) with Faster R-CNN MobileNetV3-Large FPN (800\,px, FP32). Each cell shows $\text{AP}_{R40}$ / MaxRecall (\%) / FP@R / 10-bin ECE. HardVeto\_2D yields ``N/A'' in FP@R when discarding unmatched 2D candidates caps recall below the Plain $\text{score}\ge 0.3$ reference.}
\label{tab:posthoc_ablation}
\setlength{\tabcolsep}{3.0pt}
\renewcommand{\arraystretch}{1.02}
\resizebox{\textwidth}{!}{%
\begin{tabular}{lllcccc}
\toprule
\textbf{Arch.} & \textbf{Cond.} & \textbf{Cls.} & \textbf{Raw} & \textbf{TempScale\_OOF} & \textbf{HardVeto\_2D} & \textbf{SoftFusion\_2D (Ours)} \\
\midrule
 \multirow{6}{*}{PP A2} & \multirow{3}{*}{Clean-64} & Car & 78.48\,/\,\textbf{84.6}\,/\,4116\,/\,0.185 & 78.13\,/\,\textbf{84.6}\,/\,4179\,/\,0.156 & \textbf{78.66}\,/\,84.6\,/\,4094\,/\,0.186 & 78.38\,/\,\textbf{84.6}\,/\,\textbf{3440}\,/\,\textbf{0.080} \\
  &  & Ped. & 49.57\,/\,\textbf{71.6}\,/\,3799\,/\,0.181 & 49.39\,/\,\textbf{71.6}\,/\,3790\,/\,\textbf{0.044} & 52.62\,/\,70.4\,/\,2270\,/\,0.176 & \textbf{53.39}\,/\,\textbf{71.6}\,/\,\textbf{2046}\,/\,0.055 \\
  &  & Cyc. & 62.10\,/\,\textbf{80.1}\,/\,\textbf{1012}\,/\,0.187 & \textbf{62.13}\,/\,\textbf{80.1}\,/\,1019\,/\,\textbf{0.048} & 42.50\,/\,47.1\,/\,N/A\,/\,0.168 & 61.44\,/\,\textbf{80.1}\,/\,1019\,/\,0.052 \\
\cmidrule(lr){2-7}
  & \multirow{3}{*}{16-Beam} & Car & 64.83\,/\,\textbf{72.0}\,/\,993\,/\,0.177 & 64.55\,/\,\textbf{72.0}\,/\,1007\,/\,0.132 & \textbf{65.04}\,/\,71.9\,/\,992\,/\,0.176 & 64.99\,/\,\textbf{72.0}\,/\,\textbf{975}\,/\,\textbf{0.070} \\
  &  & Ped. & 43.59\,/\,\textbf{64.7}\,/\,268\,/\,0.174 & 43.30\,/\,\textbf{64.7}\,/\,266\,/\,\textbf{0.029} & \textbf{47.28}\,/\,64.1\,/\,212\,/\,0.156 & 46.76\,/\,\textbf{64.7}\,/\,\textbf{191}\,/\,0.054 \\
  &  & Cyc. & 39.10\,/\,\textbf{56.6}\,/\,52\,/\,0.184 & 39.12\,/\,\textbf{56.6}\,/\,51\,/\,\textbf{0.038} & 34.94\,/\,41.0\,/\,\textbf{40}\,/\,0.152 & \textbf{41.30}\,/\,\textbf{56.6}\,/\,42\,/\,0.048 \\
\midrule
 \multirow{6}{*}{SECOND S2} & \multirow{3}{*}{Clean-64} & Car & 81.38\,/\,\textbf{86.7}\,/\,3657\,/\,0.178 & 81.03\,/\,\textbf{86.7}\,/\,3647\,/\,0.150 & \textbf{81.55}\,/\,86.7\,/\,3654\,/\,0.179 & 81.09\,/\,\textbf{86.7}\,/\,\textbf{3030}\,/\,\textbf{0.081} \\
  &  & Ped. & 50.58\,/\,\textbf{73.1}\,/\,2334\,/\,0.178 & 50.11\,/\,\textbf{73.1}\,/\,2378\,/\,\textbf{0.056} & \textbf{52.85}\,/\,71.9\,/\,1704\,/\,0.162 & 52.85\,/\,\textbf{73.1}\,/\,\textbf{1662}\,/\,0.060 \\
  &  & Cyc. & 67.77\,/\,\textbf{83.0}\,/\,\textbf{890}\,/\,0.171 & 67.74\,/\,\textbf{83.0}\,/\,970\,/\,\textbf{0.043} & 45.81\,/\,48.4\,/\,N/A\,/\,0.148 & \textbf{68.45}\,/\,\textbf{83.0}\,/\,919\,/\,0.063 \\
\cmidrule(lr){2-7}
  & \multirow{3}{*}{16-Beam} & Car & 67.30\,/\,\textbf{73.5}\,/\,973\,/\,0.169 & 67.09\,/\,\textbf{73.5}\,/\,984\,/\,0.123 & 67.54\,/\,73.4\,/\,969\,/\,0.167 & \textbf{67.58}\,/\,\textbf{73.5}\,/\,\textbf{936}\,/\,\textbf{0.071} \\
  &  & Ped. & 46.45\,/\,\textbf{66.3}\,/\,139\,/\,0.165 & 46.21\,/\,\textbf{66.3}\,/\,145\,/\,\textbf{0.028} & \textbf{49.87}\,/\,65.7\,/\,\textbf{119}\,/\,0.139 & 48.47\,/\,\textbf{66.3}\,/\,145\,/\,0.058 \\
  &  & Cyc. & 44.27\,/\,\textbf{60.4}\,/\,33\,/\,0.168 & 44.42\,/\,\textbf{60.4}\,/\,32\,/\,\textbf{0.028} & 38.86\,/\,43.1\,/\,26\,/\,0.127 & \textbf{46.69}\,/\,\textbf{60.4}\,/\,\textbf{25}\,/\,0.053 \\
\bottomrule
\end{tabular}%
}
\end{table*}

%% file: tables/tab4_latency_pareto.tex
\begin{table*}[t]
\centering
\caption{RTX 3060 12\,GB batch-1 latency (100 frames $\times$ 3 repeats after warmup) and 3,769-frame speed--accuracy Pareto under SoftFusion\_2D (both architectures 3-seed mean). CPU projection + association adds only 1.44\,ms mean (3.66\,ms P95). Standalone 3D mean latencies are 28.01\,ms (PP Clean), 24.75\,ms (PP 16-Beam), 40.65\,ms (SECOND Clean), and 35.84\,ms (SECOND 16-Beam). Analytical parallel bound is $\max(T_{3\text{D}}, T_{2\text{D}}) + T_{\text{fus}}$.}
\label{tab:latency_pareto}
\setlength{\tabcolsep}{4.0pt}
\renewcommand{\arraystretch}{1.02}
\resizebox{\textwidth}{!}{%
\begin{tabular}{lllccccc}
\toprule
\textbf{Arch.} & \textbf{Cond.} & \textbf{2D Detector Variant} & \textbf{\shortstack{2D Mean\,/\,P95\\(ms)}} & \textbf{\shortstack{Seq.\ Total\\(ms\,/\,FPS)}} & \textbf{\shortstack{Par.\ Est.\\(ms\,/\,FPS)}} & \textbf{\shortstack{Car\,/\,Ped\,/\,Cyc\\AP (\%)}} & \textbf{\shortstack{Mean 3-Cls\\AP (\%)}} \\
\midrule
 \multirow{8}{*}{PP A2} & \multirow{4}{*}{Clean-64} & FRCNN-MV3-800 FP32 & 24.52\,/\,36.11 & 54.0\,/\,18.5 & 29.4\,/\,34.0 & 78.38\,/\,53.39\,/\,61.44 & \textbf{64.41} \\
  &  & FRCNN-MV3-800 FP16 & 25.17\,/\,35.82 & 54.6\,/\,18.3 & 29.4\,/\,34.0 & 78.32\,/\,53.45\,/\,61.34 & 64.37 \\
  &  & FRCNN-MV3-320 FP32 & \textbf{20.37\,/\,31.42} & \textbf{49.8\,/\,20.1} & 29.4\,/\,34.0 & 75.45\,/\,52.85\,/\,60.63 & 62.98 \\
  &  & SSDLite-MV3-320 FP32 & 31.36\,/\,42.77 & 60.8\,/\,16.4 & 32.8\,/\,30.5 & 74.80\,/\,51.22\,/\,61.46 & 62.49 \\
\cmidrule(lr){2-8}
  & \multirow{4}{*}{16-Beam} & FRCNN-MV3-800 FP32 & 24.52\,/\,36.11 & 50.7\,/\,19.7 & 26.2\,/\,38.2 & 64.99\,/\,46.76\,/\,41.30 & \textbf{51.02} \\
  &  & FRCNN-MV3-800 FP16 & 25.17\,/\,35.82 & 51.4\,/\,19.5 & 26.6\,/\,37.6 & 64.99\,/\,46.80\,/\,41.23 & 51.00 \\
  &  & FRCNN-MV3-320 FP32 & \textbf{20.37\,/\,31.42} & \textbf{46.6\,/\,21.5} & 26.2\,/\,38.2 & 62.50\,/\,46.04\,/\,39.02 & 49.19 \\
  &  & SSDLite-MV3-320 FP32 & 31.36\,/\,42.77 & 57.5\,/\,17.4 & 32.8\,/\,30.5 & 61.71\,/\,45.22\,/\,38.39 & 48.44 \\
\midrule
 \multirow{8}{*}{SECOND S2} & \multirow{4}{*}{Clean-64} & FRCNN-MV3-800 FP32 & 24.52\,/\,36.11 & 66.6\,/\,15.0 & 42.1\,/\,23.8 & 81.09\,/\,52.85\,/\,68.45 & \textbf{67.46$\pm$0.65} \\
  &  & FRCNN-MV3-800 FP16 & 25.17\,/\,35.82 & 67.3\,/\,14.9 & 42.1\,/\,23.8 & 81.08\,/\,52.90\,/\,68.39 & 67.46$\pm$0.65 \\
  &  & FRCNN-MV3-320 FP32 & \textbf{20.37\,/\,31.42} & \textbf{62.5\,/\,16.0} & 42.1\,/\,23.8 & 78.05\,/\,52.90\,/\,66.81 & 65.92$\pm$0.83 \\
  &  & SSDLite-MV3-320 FP32 & 31.36\,/\,42.77 & 73.4\,/\,13.6 & 42.1\,/\,23.8 & 77.55\,/\,52.23\,/\,68.02 & 65.94$\pm$0.84 \\
\cmidrule(lr){2-8}
  & \multirow{4}{*}{16-Beam} & FRCNN-MV3-800 FP32 & 24.52\,/\,36.11 & 61.8\,/\,16.2 & 37.3\,/\,26.8 & 67.58\,/\,48.47\,/\,46.69 & \textbf{54.24$\pm$0.42} \\
  &  & FRCNN-MV3-800 FP16 & 25.17\,/\,35.82 & 62.4\,/\,16.0 & 37.3\,/\,26.8 & 67.58\,/\,48.51\,/\,46.64 & 54.24$\pm$0.39 \\
  &  & FRCNN-MV3-320 FP32 & \textbf{20.37\,/\,31.42} & \textbf{57.6\,/\,17.3} & 37.3\,/\,26.8 & 65.26\,/\,47.41\,/\,44.32 & 52.33$\pm$0.21 \\
  &  & SSDLite-MV3-320 FP32 & 31.36\,/\,42.77 & 68.6\,/\,14.6 & 37.3\,/\,26.8 & 64.40\,/\,47.30\,/\,44.16 & 51.95$\pm$0.11 \\
\bottomrule
\end{tabular}%
}
\end{table*}